\documentclass[10pt,twocolumn,letterpaper]{article}

\usepackage[pagenumbers]{cvpr} % To force page numbers, e.g. for an arXiv version

\definecolor{cvprblue}{rgb}{0.21,0.49,0.74}
\usepackage[pagebackref,breaklinks,colorlinks,allcolors=cvprblue]{hyperref}
\usepackage{multirow}
\usepackage{ifpdf}

\title{SGDG-MRE: Satellite-Guided Dual-Granularity Mixture of Radar Experts \\ for Multi-Modal Precipitation Nowcasting}

\ifpdf
\author{
    Qifeng Zhou,
    Baoquan Zhang\thanks{Corresponding author.},
    Xiang Fan,
    Kenghong Lin,
    Xutao Li,
    Yunming Ye\\
    Harbin Institute of Technology, Shenzhen\\
    {\tt\small
    \{25s051012, 25s151022\}@stu.hit.edu.cn,}\\
    {\tt\small
    \{baoquanzhang, linkenghong, lixutao, yeyunming\}@hit.edu.cn}
}
\else
\newcommand{\SGDGAuthorBlock}{%
\begin{tabular}{c}
\textbf{Qifeng~Zhou}\quad \textbf{Baoquan~Zhang}\textsuperscript{*}\quad \textbf{Xiang~Fan}\\
\textbf{Kenghong~Lin}\quad \textbf{Xutao~Li}\quad \textbf{Yunming~Ye}\\
Harbin Institute of Technology, Shenzhen\\
    {\small\ttfamily \{25s051012, 25s151022\}@stu.hit.edu.cn}\\
    {\small\ttfamily \{baoquanzhang, linkenghong, lixutao, yeyunming\}@hit.edu.cn}\\
    {\small \textsuperscript{*}Corresponding author: Baoquan Zhang}
\end{tabular}%
}
\author{\SGDGAuthorBlock}
\fi

\begin{document}
\maketitle
\begin{abstract}
Multimodal precipitation nowcasting integrates radar and satellite observations to predict precipitation evolution, yet accurate forecasting at longer lead times and during extreme events remains challenging. Recent methods have made progress by fusing spatially and temporally aligned observations from the two modalities. However, temporal alignment of observations does not necessarily imply synchronized predictive information.
To figure out this issue, in this paper, we analyze precipitation evolution and identify two key findings: (1) the predictive signals from the two modalities exhibit temporal offsets, as satellite-observed cloud development can precede radar echo intensification; and (2) similar radar histories can lead to different futures, yet satellite histories already show distinct cloud development. These findings suggest that directly fusing radar and satellite features under the assumption of temporal synchrony overlooks their asymmetric predictive roles, whereas satellite-observed cloud development can serve as a predictive prior to guide subsequent radar modeling. 
To this end, we propose a novel Satellite-Guided Dual-Granularity Mixture of Radar Experts framework for multimodal precipitation nowcasting, called SGDG-MRE. Specifically, we first model cloud development from satellite observations to establish a predictive prior, and then use this prior to guide dual-granularity expert routing for radar dynamics modeling. Frame-wise routing selects radar attention experts for different future frames, while token-wise routing further selects local spatiotemporal experts at individual positions.
Extensive experiments on SEVIR and MMGD demonstrate improved forecasting performance, particularly at longer lead times and for strong precipitation.
\end{abstract}    
\section{Introduction}
\label{sec:intro}
Accurate precipitation nowcasting is essential for timely weather warnings and disaster risk reduction~\cite{zhang2020progress, sun2014use}. Radar observations provide the primary signal for precipitation evolution, but offer limited information about developing convection before substantial echoes emerge~\cite{mecikalski2006forecasting, roberts2003nowcasting, yipeng2019review}. In contrast, satellite observations offer complementary information about cloud structure and development~\cite{zhuge2018summertime, sieglaff2011nowcasting}, motivating multimodal precipitation nowcasting approaches that integrate radar and satellite data~\cite{yu2025pimmnet, niu2025m4caster}. Nevertheless, reliable nowcasting at longer forecast horizons and under extreme precipitation remains challenging.

\begin{figure}[t]
    \centering

    % (a)
    \begin{subfigure}[c]{\columnwidth}
        \begin{minipage}[c]{0.05\linewidth}
            \centering
            \footnotesize (a)
        \end{minipage}%
        \hfill
        \begin{minipage}[c]{0.93\linewidth}
            \centering
            \includegraphics[width=\linewidth]{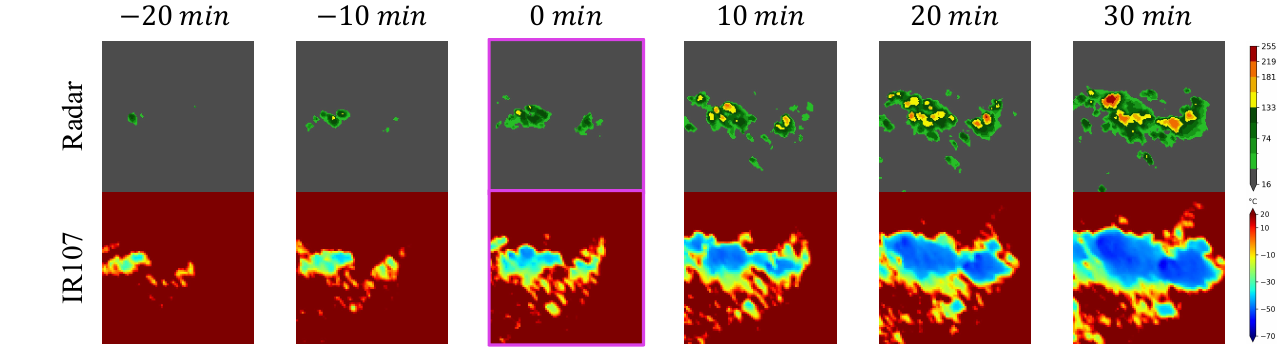}
        \end{minipage}
        \phantomsubcaption
        \label{fig:intro1a}
    \end{subfigure}

    \vspace{3pt}

    % (b)
    \begin{subfigure}[c]{\columnwidth}
        \begin{minipage}[c]{0.05\linewidth}
            \centering
            \footnotesize (b)
        \end{minipage}%
        \hfill
        \begin{minipage}[c]{0.93\linewidth}
            \centering
            \includegraphics[width=\linewidth]{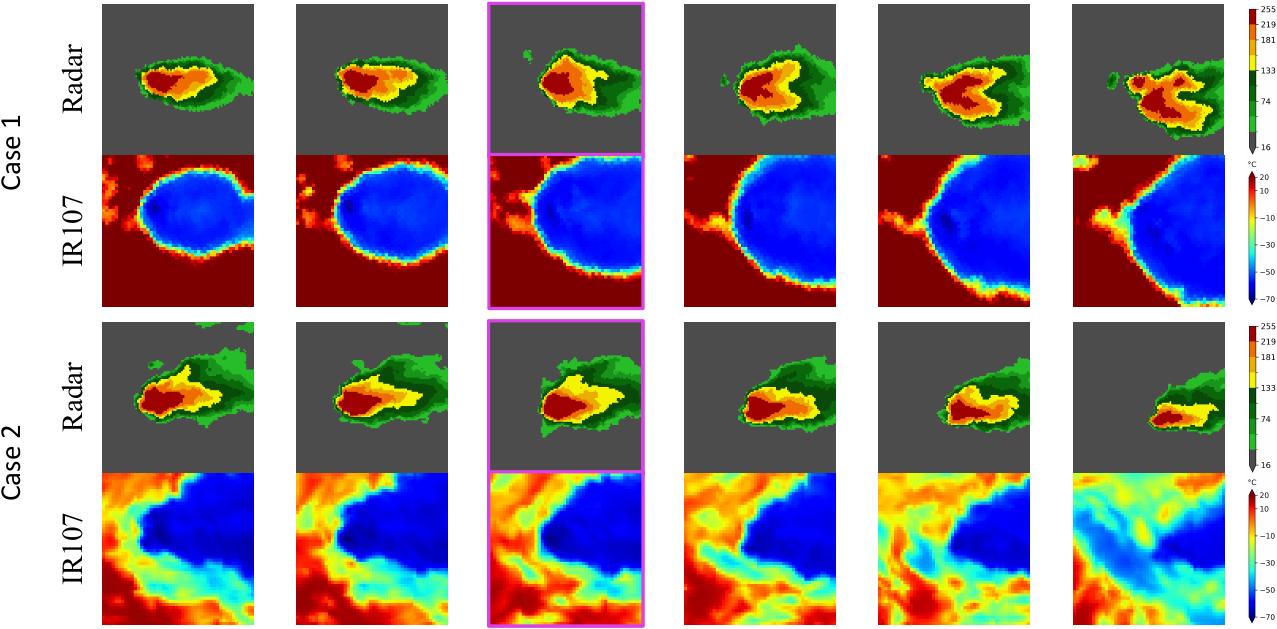}
        \end{minipage}
        \phantomsubcaption
        \label{fig:intro1b}
    \end{subfigure}

    \caption{\textbf{Our Motivation:}
    (a) Satellite-observed cloud development can precede radar echo intensification.
    (b) Similar radar histories are followed by divergent future evolution, yet the corresponding satellite histories already reveal distinct cloud structures.}
    \label{fig:motivation}
\end{figure}

Recent multimodal methods exploit complementary radar and satellite observations through different fusion strategies. RAIN-F+ integrates multisource observations based on a U-Net  model~\cite{choi2021rain}; CM-STJointNet jointly predicts radar echoes and satellite imagery~\cite{zheng2024cross}; and PiMMNet addresses asynchronous cross-modal evolution through motion-space alignment~\cite{yu2025pimmnet}. Despite these advances, existing approaches primarily focus on feature fusion, joint prediction, or motion alignment. However, how radar and satellite observations differ in the predictive information they provide for future radar evolution remains less explored.
To investigate this question, in Fig.~\ref{fig:motivation}, we analyze precipitation evolution and identify two key observations: \textit{(1) Satellite-observed cloud development can precede radar echo intensification.} As shown in Fig.~\ref{fig:intro1a}, satellite observations (IR107) already reveal a blue cold-cloud region during the historical period ($-20$ to $0$ min), while radar observations show only weak green echoes. By $+30$ min, strong orange radar echoes emerge in the corresponding region; \textit{(2) Similar radar histories can lead to different futures, yet satellite histories already show distinct cloud development.} 
As shown in Fig.~\ref{fig:intro1b}, despite similar historical radar echoes, Case 1 exhibits a blue cold-cloud region with a clear boundary, whereas Case 2 shows a more diffuse cloud structure. Subsequently, strong radar echoes continue to expand in Case 1 but gradually shrink in Case 2.
These observations suggest that satellite histories provide predictive information: cloud development can offer early indications of subsequent radar echo intensification, while differences in cloud evolution can help distinguish future echo growth from decay under similar radar histories.
This motivates us to use satellite-derived information as a predictive prior to guide radar feature modeling for precipitation nowcasting.

Based on these findings, we propose \textbf{SGDG-MRE}, a Satellite-Guided Dual-Granularity Mixture of Radar Experts framework for multimodal precipitation nowcasting. Instead of treating radar and satellite as symmetric inputs to be fused, SGDG-MRE first builds a predictive prior from satellite-observed cloud development and then uses it to guide subsequent radar modeling. 
Radar forecasting involves two distinct modeling demands. Across forecast lead times, different future frames may require different information from the historical radar sequence. Within each future frame, echo growth and decay also vary across spatial locations. To address these differences, we introduce two successive routing stages. Frame-wise routing uses satellite-conditioned future features to select radar attention experts for each future frame, adapting how historical radar information is aggregated. Since the routing weights are shared across spatial locations within a frame, token-wise routing further selects local spatiotemporal experts at individual positions based on the radar-updated features.

Our main contributions can be summarized as follows:
\begin{itemize}
    \item We propose a satellite-guided radar expert selection strategy that uses satellite-derived cloud development as a predictive prior to guide the adaptive selection of radar experts, explicitly exploiting the asymmetric predictive roles of radar and satellite observations.
    \item We develop SGDG-MRE with complementary frame-wise and token-wise expert routing. Frame-wise routing adapts radar attention transformations to different input sequences and future frames, and token-wise routing further refines the resulting features through spatially adaptive local spatiotemporal experts.
    \item Extensive experiments on SEVIR and MMGD show our SGDG-MRE achieves superior performance, especially at longer lead times and  extreme precipitation.
\end{itemize}
\section{Related Work}
\label{sec:rela}

\subsection{Radar-only Precipitation Nowcasting}
Radar-only precipitation nowcasting formulates future radar echo forecasting as a spatiotemporal sequence prediction task conditioned on historical radar observations.
Existing methods can be grouped into two categories: 
\textbf{1) Deterministic prediction methods.} These approaches learn a mapping from historical radar sequences to future echo fields. Early recurrent networks, including ConvLSTM~\cite{shi2015convolutional}, PredRNN~\cite{wang2017predrnn}, and TrajGRU~\cite{shi2017deep}, capture temporal dynamics through recursive hidden-state updates. Subsequent methods explore alternative architectures for spatiotemporal modeling. SimVP~\cite{gao2022simvp} adopts a purely convolutional architecture, while Earthformer~\cite{gao2022earthformer} captures spatiotemporal dependencies through cuboid attention. MIMO-VP~\cite{ning2023mimo} combines local spatiotemporal blocks with a multi-in-multi-out prediction scheme. More recently, AlphaPre~\cite{lin2025alphapre} disentangles amplitude and phase to separately model precipitation intensity and positional changes.
\textbf{2) Probabilistic generative methods.} These approaches model forecast uncertainty and seek to alleviate blurring and the underestimation of strong echoes at longer forecast horizons. DGMR~\cite{ravuri2021skilful} generates probabilistic radar forecasts, while NowcastNet~\cite{zhang2023skilful} integrates physics-based evolution modeling with conditional generation. Diffusion-based methods further advance this direction: PreDiff~\cite{gao2023prediff} combines latent diffusion with knowledge alignment; DiffCast~\cite{yu2024diffcast} captures local stochastic variations through residual diffusion; and CasCast~\cite{gong2024cascast} cascades deterministic prediction and probabilistic diffusion modeling. FREUD~\cite{schusterbauer2026probabilistic} explores rectified flow for precipitation nowcasting.

Despite these advances, both groups rely on historical radar echoes as their observational input, which provides limited information about developing convection before substantial echoes emerge~\cite{mecikalski2006forecasting,roberts2003nowcasting,zhuge2018summertime}.
In this work, we exploit satellite-observed cloud development as a complementary predictive prior to guide radar feature modeling for future precipitation prediction.

\subsection{Multimodal Precipitation Nowcasting}
Multimodal precipitation nowcasting integrates complementary meteorological observations for precipitation forecasting.
Existing studies can be reviewed from two main perspectives:
\textbf{1) Multisource feature fusion.}
These methods integrate heterogeneous observations to enrich predictive representations. MetNet~\cite{sonderby2020metnet} combines radar and satellite observations for probabilistic forecasting, while MetNet-2~\cite{espeholt2022deep} also incorporates assimilated atmospheric states. 
RAIN-F+~\cite{choi2021rain} integrates multisource observations with a residual U-Net.  FsrGAN~\cite{niu2024fsrgan} fuses radar and satellite features through spatial-channel attention and refines predictions through adversarial learning.
Yu et al.~\cite{yu2025integrating} introduce temporal adaptive cross-modal attention and a flow-based distribution adapter for long-sequence precipitation forecasting.
M4Caster~\cite{niu2025m4caster} further enhances radar--satellite interactions through multiscale spatiotemporal modeling and bidirectional cross-attention.
\textbf{2) Cross-modal evolution modeling.}
These methods exploit relationships between cloud evolution and radar echo dynamics.
CM-STJointNet~\cite{zheng2024cross} jointly predicts radar echoes and satellite imagery, using satellite prediction as an auxiliary task to incorporate cloud motion into radar forecasting.
PiMMNet~\cite{yu2025pimmnet} addresses asynchronous cross-modal evolution through motion-space alignment, providing a shared representation of radar and satellite dynamics.

These studies advance multimodal nowcasting through feature fusion, joint prediction, and motion alignment. Our approach focuses on the asymmetric predictive roles of radar and satellite observations. Specifically, we use satellite-observed cloud development as a predictive prior to guide radar expert routing, conditioning radar feature modeling on satellite cues about future echo evolution.

\subsection{Mixture-of-Experts}
Mixture-of-Experts (MoE) models dynamically select experts based on input characteristics, encouraging expert specialization. Sparsely-Gated MoE~\cite{shazeer2017outrageously} introduces sparse gating, while Switch Transformer~\cite{fedus2022switch} simplifies expert routing and improves load balancing. V-MoE~\cite{riquelme2021scaling} extends expert routing to visual tokens. Conventional MoE architectures mainly use feed-forward networks (FFNs) as experts. UMoE~\cite{yang2026umoe} reformulates attention computation to enable a unified expert design for attention and FFN modules.

Recently, MoE has also been applied to weather forecasting. Spatial MoE~\cite{dryden2022spatial} exploits spatial structure, while VA-MoE~\cite{chen2025vamoe} specializes experts for meteorological variables. MoCast~\cite{wu2026mocast} employs motion-guided multiscale experts to model source–sink processes, using motion information derived from mean and fluctuating turbulent components. PA-Net~\cite{xiao2026pa} dynamically adjusts the number of activated experts based on local precipitation intensity, allocating more experts to heavy rainfall regions to improve long-tail precipitation prediction. These studies demonstrate the benefits of adaptive expert modeling for precipitation forecasting. In contrast, SGDG-MRE approaches expert routing from a different perspective, using satellite-derived predictive priors to guide frame-wise radar expert selection, while the resulting radar-updated features drive token-wise routing to local spatiotemporal experts.

\section{Methodology}

\begin{figure*}[t]
    \centering
    \includegraphics[width=0.98\textwidth]{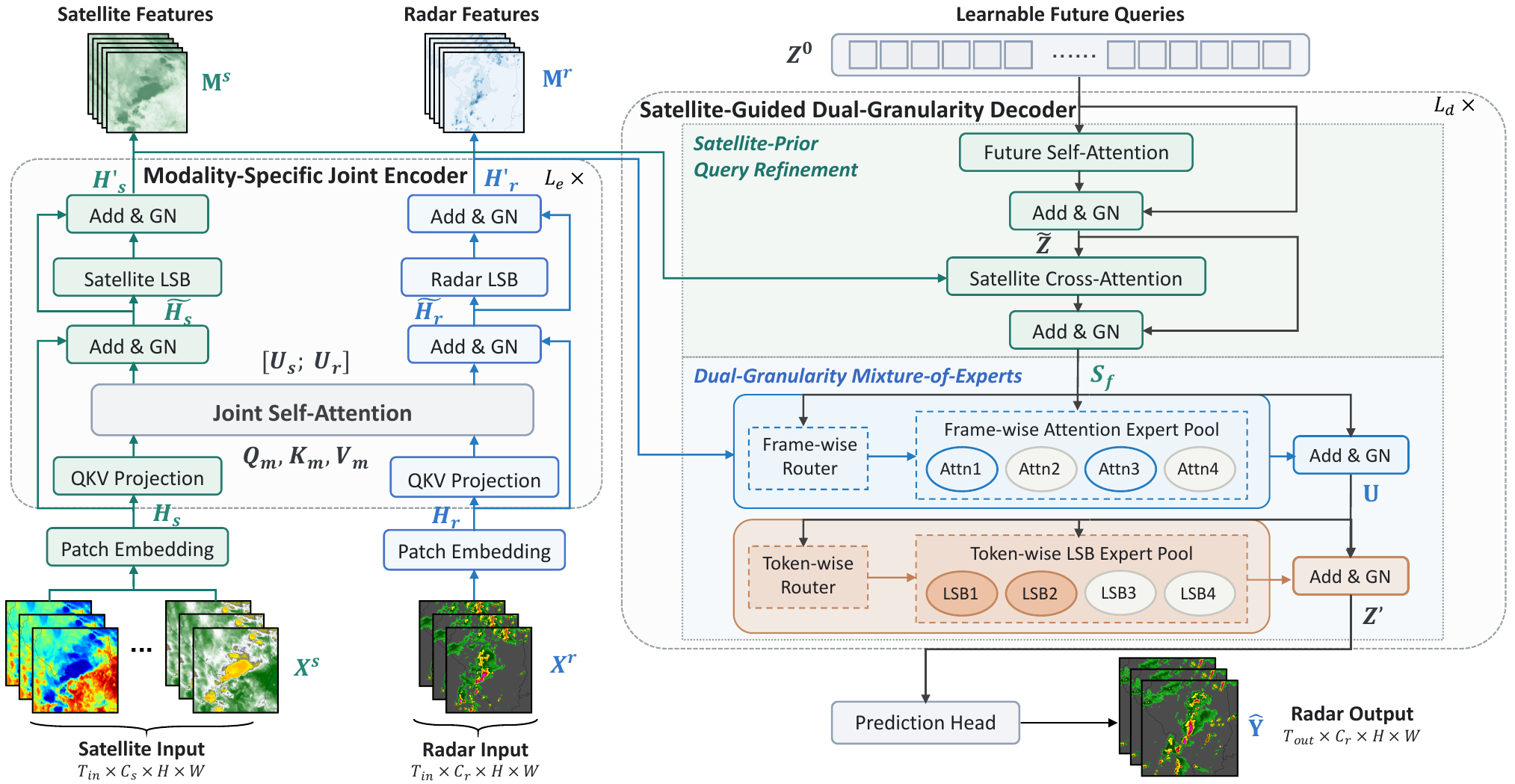}
    \caption{\textbf{Overview of SGDG-MRE,} 
    which consists of a Modality-Specific Joint Encoder and a Satellite-Guided Dual-Granularity Decoder. Here, the encoder maps historical radar and satellite sequences into modality-specific features. Then, the decoder uses satellite features to refine future queries, which aggregate radar features through frame-wise attention. The resulting tokens are further routed to local spatiotemporal experts through token-wise routing. Finally, a prediction head maps the decoded features to future radar sequence.
    }
    \label{fig:framework}
\end{figure*}

\subsection{Problem Definition}
Following~\cite{yu2025pimmnet}, we formulate precipitation nowcasting as predicting future radar echoes from historical radar and satellite sequences $\mathbf{X}^{r}\in\mathbb{R}^{T_{\mathrm{in}}\times C_r\times H\times W}$ and $\mathbf{X}^{s}\in\mathbb{R}^{T_{\mathrm{in}}\times C_s\times H\times W}$:
\begin{equation}
    \hat{\mathbf{Y}} = \mathcal{F}_{\theta}(\mathbf{X}^{r},\mathbf{X}^{s}),
    \label{eq:problem_formulation}
\end{equation}
where $\hat{\mathbf{Y}},\mathbf{Y}\in\mathbb{R}^{T_{\mathrm{out}}\times C_r\times H\times W}$ denote the predicted and ground-truth radar sequences, respectively. Here, $T_{\mathrm{in}}$ and $T_{\mathrm{out}}$ are the input and output sequence lengths, $C_r$ and $C_s$ denote the channel numbers ($C_r=1$), $H$ and $W$ are the spatial dimensions, and $\theta$ represents the model parameters.

\subsection{Overview of SGDG-MRE Framework}
As discussed in Sec.~\ref{sec:intro}, satellite observations can reveal cloud development before radar echo intensification and provide distinct predictive cues when radar histories appear similar. These observations motivate SGDG-MRE to use satellite-derived information as a predictive prior to guide subsequent radar modeling. In addition, precipitation forecasting involves different modeling demands across forecast lead times and spatial locations: the historical radar information needed for each future frame may vary, while local echo growth and decay can differ within the same frame. We therefore adopt frame-wise routing to adapt radar attention for each future frame and token-wise routing to provide position-dependent local spatiotemporal transformations.

As illustrated in Fig.~\ref{fig:framework}, the historical radar sequence $\mathbf{X}^r$ and satellite sequence $\mathbf{X}^s$ are first processed by the Modality-Specific Joint Encoder to produce radar features $\mathbf{M}^r$ and satellite features $\mathbf{M}^s$. Starting from learnable future queries $\mathbf{Z}^0$, the Satellite-Guided Dual-Granularity Decoder updates future features layer by layer. In each layer, Satellite-Prior Query Refinement incorporates $\mathbf{M}^s$ into the future queries, producing satellite-refined features $\mathbf{S}_f$. Within the Dual-Granularity Mixture-of-Experts, $\mathbf{S}_f$ guides frame-wise expert selection and serves as the queries for radar attention. The selected experts aggregate information from $\mathbf{M}^r$ to produce radar-updated features $\mathbf{U}$. Token-wise routing then uses $\mathbf{U}$ to select and combine local spatiotemporal expert outputs at individual positions, yielding $\mathbf{Z}'$. Finally, a shared prediction head maps the final decoder output to the complete future radar sequence $\widehat{\mathbf{Y}}$. The following subsections detail the encoder and decoder.

\subsection{Modality-Specific Joint Encoder}
Radar and satellite observations provide different views of the same evolving weather system. We use modality-specific transformations to accommodate these differences while exchanging information through joint attention~\cite{liang2024mixture}. As shown in Fig.~\ref{fig:framework}, separate patch embeddings project $\mathbf{X}^r$ and $\mathbf{X}^s$ into a common $D$-dimensional feature space. Spatial and temporal embeddings are then added to obtain $\mathbf{H}_m$, where $m\in\{r,s\}$ denotes the modality. The features pass through $L_e$ encoder layers to produce $\mathbf{M}^r$ and $\mathbf{M}^s$ for the decoder.

Within each encoder layer, modality-specific projections generate queries, keys, and values:
\begin{equation}
\mathbf{Q}_m=\mathbf{H}_m\mathbf{W}_m^Q,\;
\mathbf{K}_m=\mathbf{H}_m\mathbf{W}_m^K,\;
\mathbf{V}_m=\mathbf{H}_m\mathbf{W}_m^V,
\label{eq:encoder_qkv}
\end{equation}
where $\mathbf{W}_m^Q$, $\mathbf{W}_m^K$, and $\mathbf{W}_m^V$ are the projection matrices for modality $m$.
We concatenate the queries along the frame dimension as $\mathbf{Q}=[\mathbf{Q}_r;\mathbf{Q}_s]$, with $\mathbf{K}$ and $\mathbf{V}$ constructed similarly. Joint self-attention exchanges information across modalities:
\begin{equation}
[\mathbf{U}_r;\mathbf{U}_s]
=
\mathrm{Attn}(\mathbf{Q},\mathbf{K},\mathbf{V}),
\label{eq:encoder_joint_attn}
\end{equation}
where $\mathrm{Attn}$ denotes multi-head attention. Then we apply modality-specific output projections, residual connections with $\mathbf{H}_m$, and group normalization (GN) to obtain $\widetilde{\mathbf{H}}_m$.

The updated features $\widetilde{\mathbf{H}}_m$ pass through modality-specific Local Spatiotemporal Blocks (LSBs), each consisting of two 3D convolutional layers to model local spatiotemporal dependencies. A residual connection and GN produce $\mathbf{H}'_m$, which serves as the input to the next encoder layer.

\begin{figure*}[t]
    \centering

    \begin{subfigure}[c]{0.49\textwidth}
        \centering
        \includegraphics[width=\linewidth]{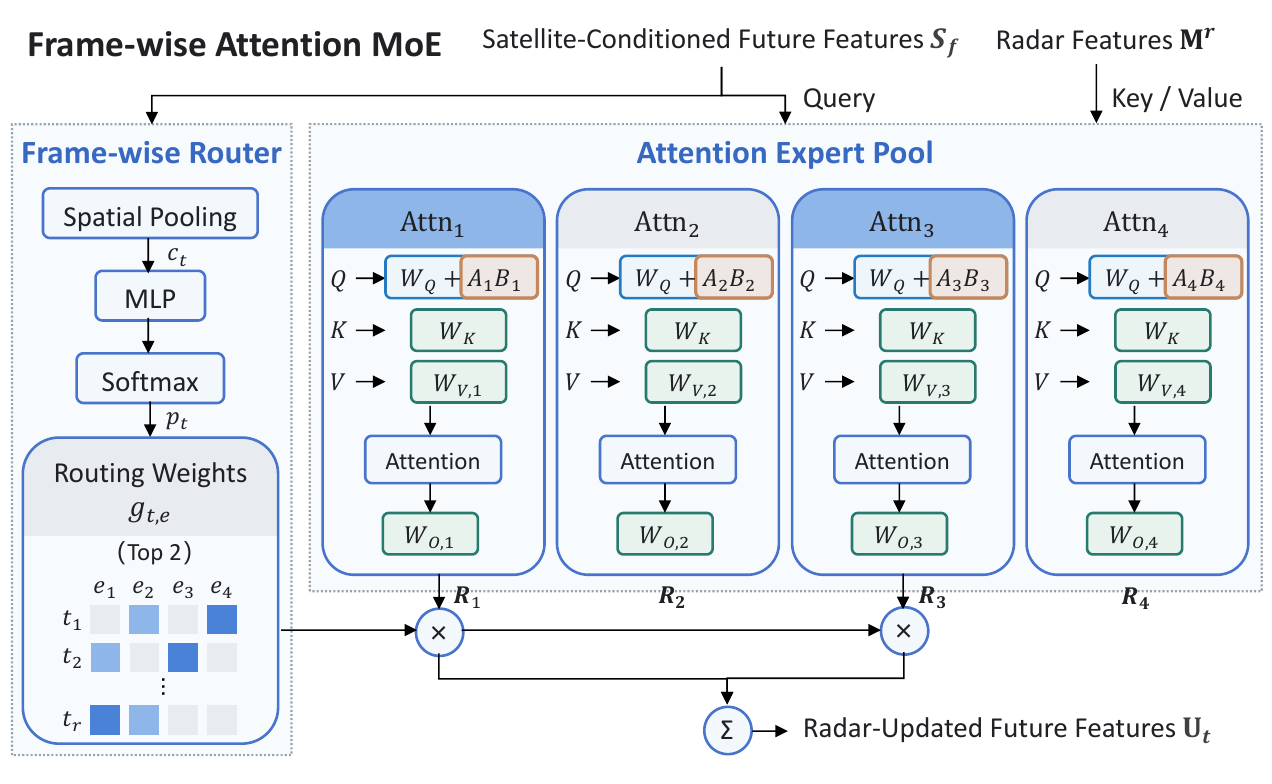}
        \caption{Frame-wise Attention MoE.}
        \label{fig:frame_moe}
    \end{subfigure}%
    \hfill
    \begin{subfigure}[c]{0.49\textwidth}
        \centering
        \includegraphics[width=\linewidth]{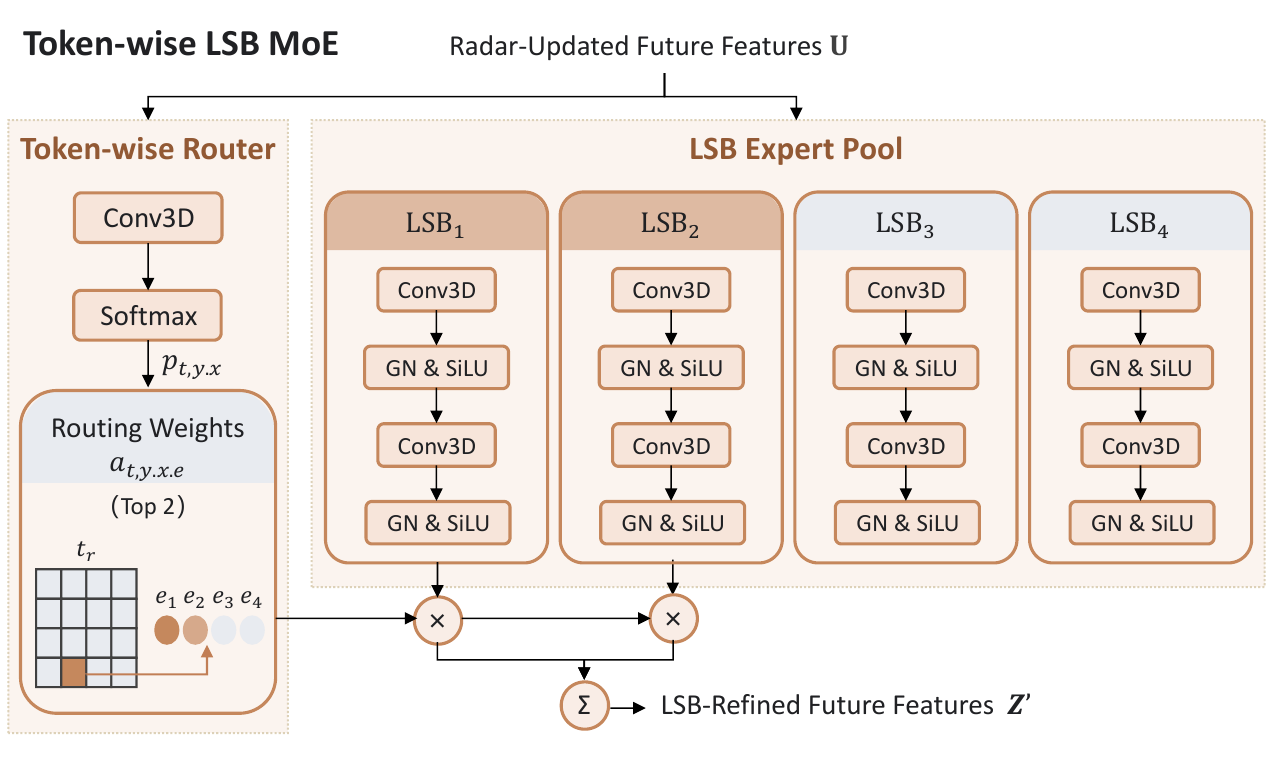}
        \caption{Token-wise LSB MoE.}
        \label{fig:token_moe}
    \end{subfigure}

    \caption{Detailed architectures of the Frame-wise Attention MoE and Token-wise LSB MoE in the proposed dual-granularity framework.}
    \label{fig:moe_details}
\end{figure*}

\subsection{Satellite-Guided Dual-Granularity Decoder}
Satellite observations can reveal cloud development before radar echo intensification and provide distinct predictive cues when radar histories appear similar. Motivated by these observations, we design the decoder to incorporate satellite information before radar modeling. To accommodate varying modeling demands across forecast lead times and spatially heterogeneous echo evolution, we combine frame-wise routing to adapt radar attention with token-wise routing to provide position-dependent local spatiotemporal transformations.

As shown in Fig.~\ref{fig:framework}, the Satellite-Guided Dual-Granularity Decoder consists of $L_d$ stacked layers, initialized with learnable future queries $\mathbf{Z}^0$ and conditioned on the encoded satellite and radar features $\mathbf{M}^s$ and $\mathbf{M}^r$. Each layer contains Satellite-Prior Query Refinement followed by a Dual-Granularity Mixture-of-Experts module, comprising a Frame-wise Attention MoE and a Token-wise LSB MoE. A shared prediction head maps the final decoder features to the complete future radar sequence $\widehat{\mathbf{Y}}$.

\subsubsection{Satellite-Prior Query Refinement}
Given the input features $\mathbf{Z}$ of a decoder layer, we first apply self-attention to capture dependencies across future queries. The resulting features then attend to the satellite features $\mathbf{M}^s$, which provide keys and values for cross-attention. With residual connections and group normalization, the process is formulated as
\begin{equation}
\begin{aligned}
\widetilde{\mathbf{Z}} &=
\mathrm{GN}\left(
\mathbf{Z}+\mathrm{SelfAttn}(\mathbf{Z})
\right),\\
\mathbf{S}_f &=
\mathrm{GN}\left(
\widetilde{\mathbf{Z}}+
\mathrm{CrossAttn}(\widetilde{\mathbf{Z}},\mathbf{M}^s)
\right).
\end{aligned}
\label{eq:satellite_prior}
\end{equation}
The resulting $\mathbf{S}_f$ serves as the satellite-derived predictive prior for subsequent radar expert routing.

\begin{table*}[t]
    \centering
    \caption{Quantitative comparison on SEVIR and MMGD. Bold indicates the best result, and underlining indicates the best baseline result.}
    \label{tab:main_results}

    \small
    \setlength{\tabcolsep}{10.5pt}
    \renewcommand{\arraystretch}{0.85}

    % Formatting commands
    \newcommand{\SageBlank}{\phantom{0.0000}}
    \newcommand{\SageBest}[1]{\underline{#1}}

    % Keep compact PDF spacing. HTML needs ordinary line breaks.
\ifpdf
    % Ours: best overall result
    % Same font size for metric and percentage
    \newcommand{\SageOurs}[2]{%
        \shortstack[c]{%
            \textbf{#1}\\[-1pt]
            \textbf{(#2\%)}%
        }%
    }

    % Ours: not the best overall result
    \newcommand{\SageOursPlain}[2]{%
        \shortstack[c]{%
            #1\\[-1pt]
            (#2\%)%
        }%
    }
\else
    % Ours: best overall result
    % Same font size for metric and percentage
    \newcommand{\SageOurs}[2]{%
        \shortstack[c]{%
            \textbf{#1}\\
            \textbf{(#2\%)}%
        }%
    }

    % Ours: not the best overall result
    \newcommand{\SageOursPlain}[2]{%
        \shortstack[c]{%
            #1\\
            (#2\%)%
        }%
    }
\fi

    % Vertically centered Ours label
    \newcommand{\SageOursLabel}{%
        \raisebox{0.5\baselineskip}{\textbf{Ours}}%
    }

    \resizebox{0.95\textwidth}{!}{%
    \begin{tabular}{@{}cllcccccc@{}}
        \toprule
        Dataset
        & Type
        & Model
        & $\mathrm{HSS}\text{-}m\uparrow$
        & $\mathrm{CSI}\text{-}m\uparrow$
        & $\mathrm{CSI}^{4}\text{-}m\uparrow$
        & $\mathrm{CSI}^{16}\text{-}m\uparrow$
        & $\mathrm{CSI}\text{-}\mathrm{th}^{\mathrm{1st}}\uparrow$
        & $\mathrm{CSI}\text{-}\mathrm{th}^{\mathrm{2nd}}\uparrow$ \\
        \midrule

        % ============ SEVIR ============
        \multirow{12}{*}{\rotatebox[origin=c]{90}{SEVIR}}
        & \multirow{5}{*}{Deterministic}
        & SimVP
        & 0.2403 & 0.1896 & 0.1913 & 0.2057 & 0.1198 & 0.0009 \\
        & & Earthformer
        & 0.2559 & 0.2045 & 0.2113 & 0.2282 & 0.1540 & 0.0032 \\
        & & PastNet
        & 0.2571 & 0.2053 & 0.2120 & 0.2147 & 0.1035 & 0.0047 \\
        & & EarthFarseer
        & 0.2638 & 0.2078 & 0.2070 & 0.2192 & 0.1343 & 0.0069 \\
        & & MIMO-VP
        & 0.2636 & 0.2113 & 0.2069 & 0.2141 & 0.1213 & 0.0013 \\
        \cmidrule(lr){2-9}

        & \multirow{3}{*}{Generative}
        & NowcastNet
        & 0.2760 & 0.2106 & 0.2549 & 0.3370 & 0.1598 & 0.0234 \\
        & & CasCast
        & 0.2750 & 0.2134 & 0.2515 & 0.3498 & 0.1451 & 0.0287 \\
        & & DiffCast
        & 0.2893 & 0.2259 & 0.2691 & 0.3601 & 0.1579 & 0.0286 \\
        \cmidrule(lr){2-9}

        & \multirow{3}{*}{Multi-modal}
        & RAIN-F+
        & 0.2481 & 0.2014 & 0.2097 & 0.2234 & 0.1150 & 0.0106 \\
        & & CM-STJointNet
        & 0.2657 & 0.2133 & 0.2291 & 0.2529 & 0.1438 & 0.0110 \\
        & & PiMMNet
        & \SageBest{0.3078}
        & \SageBest{0.2380}
        & \SageBest{0.2838}
        & \SageBest{0.3946}
        & \SageBest{0.1862}
        & \SageBest{0.0374} \\
        \cmidrule(lr){2-9}

        & & \SageOursLabel
        & \SageOurs{0.3340}{+8.51}
        & \SageOurs{0.2581}{+8.45}
        & \SageOurs{0.3303}{+16.38}
        & \SageOurs{0.4369}{+10.72}
        & \SageOurs{0.2057}{+10.47}
        & \SageOurs{0.0413}{+10.43} \\

        \midrule

        % ============ MMGD ============
        \multirow{12}{*}{\rotatebox[origin=c]{90}{MMGD}}
        & \multirow{5}{*}{Deterministic}
        & SimVP
        & 0.2651 & 0.1941 & 0.2089 & 0.2671 & 0.2183 & 0.0495 \\
        & & Earthformer
        & 0.2569 & 0.1888 & 0.1985 & 0.2196 & 0.2137 & 0.0486 \\
        & & PastNet
        & 0.2467 & 0.1922 & 0.2064 & 0.2277 & 0.2137 & 0.0440 \\
        & & EarthFarseer
        & 0.2451 & 0.1789 & 0.1858 & 0.2227 & 0.1964 & 0.0446 \\
        & & MIMO-VP
        & 0.2435 & 0.1774 & 0.1786 & 0.2175 & 0.1995 & 0.0353 \\
        \cmidrule(lr){2-9}

        & \multirow{3}{*}{Generative}
        & NowcastNet
        & 0.2773 & 0.2114 & \SageBest{0.2801}
        & 0.4174 & 0.2335 & 0.0802 \\
        & & CasCast
        & 0.2631 & 0.1968 & 0.2636
        & \textbf{\SageBest{0.4559}}
        & 0.2162 & 0.0738 \\
        & & DiffCast
        & 0.2790 & 0.2029 & 0.2701
        & 0.4267 & 0.2231 & 0.0737 \\
        \cmidrule(lr){2-9}

        & \multirow{3}{*}{Multi-modal}
        & RAIN-F+
        & 0.2583 & 0.1861 & 0.1979 & 0.2202 & 0.2047 & 0.0523 \\
        & & CM-STJointNet
        & 0.2483 & 0.1805 & 0.1936 & 0.2266 & 0.2072 & 0.0376 \\
        & & PiMMNet
        & \SageBest{0.2904}
        & \SageBest{0.2230}
        & 0.2771
        & 0.4222
        & \SageBest{0.2529}
        & \SageBest{0.0808} \\
        \cmidrule(lr){2-9}

        & & \SageOursLabel
        & \SageOurs{0.3212}{+10.61}
        & \SageOurs{0.2345}{+5.16}
        & \SageOurs{0.3137}{+12.00}
        & \SageOursPlain{0.4428}{-2.87}
        & \SageOurs{0.2665}{+5.38}
        & \SageOurs{0.0892}{+10.40} \\

        \bottomrule
    \end{tabular}%
    }
\end{table*}

\subsubsection{Dual-Granularity Mixture-of-Experts}
As shown in Fig.~\ref{fig:moe_details}, this module consists of a Frame-wise Attention MoE followed by a Token-wise LSB MoE. The former adapts the aggregation of historical radar information for each future frame, but shares expert routing weights across spatial locations. Since precipitation evolution varies spatially within each frame, the latter further employs position-dependent routing to select local spatiotemporal experts for the radar-updated features.

\noindent\textbf{Frame-wise Attention MoE.}
As illustrated in Fig.~\ref{fig:frame_moe}, the frame-wise router takes the satellite-conditioned features $\mathbf{S}_f$ as input. For each future frame $t$, spatial average and max pooling are applied to $\mathbf{S}_{f,t}$, and the concatenated features are passed through an MLP and Softmax:
\begin{equation}
\begin{aligned}
\mathbf{c}_t &= [\mathrm{AvgPool}(\mathbf{S}_{f,t});
                 \mathrm{MaxPool}(\mathbf{S}_{f,t})],\\
\mathbf{p}_t &= \mathrm{Softmax}(\mathrm{MLP}(\mathbf{c}_t)).
\end{aligned}
\label{eq:frame_router}
\end{equation}
Here, $\mathbf{p}_t\in\mathbb{R}^E$ denotes the probabilities over $E$ experts. The Top-2 probabilities are renormalized to obtain routing weights $g_{t,e}$, shared across spatial locations within each frame.

The attention expert pool takes $\mathbf{S}_f$ as queries and $\mathbf{M}^r$ as keys and values. All experts share the base query and key projections, while each expert learns a low-rank query update:
\begin{equation}
\mathbf{W}_{Q,e}=\mathbf{W}_Q+\mathbf{A}_e\mathbf{B}_e,
\label{eq:expert_query}
\end{equation}
where $\mathbf{A}_e\in\mathbb{R}^{D\times r}$ and $\mathbf{B}_e\in\mathbb{R}^{r\times D}$ are expert-specific low-rank factors, with $r\ll D$. The value and output projections are also expert-specific. Let $\mathbf{R}_e$ denote the output of attention expert $e$, computed using its query, value, and output projections together with the shared key projection. The expert outputs are combined using the frame-wise routing weights:
\begin{equation}
\mathbf{U}_t=
\mathrm{GN}\left(
\mathbf{S}_{f,t}+
\sum_{e=1}^{E}g_{t,e}\mathbf{R}_{e,t}
\right).
\label{eq:frame_output}
\end{equation}
The resulting radar-updated features $\mathbf{U}$ are passed to the Token-wise LSB MoE.

\noindent\textbf{Token-wise LSB MoE.}
Frame-wise routing shares expert weights across spatial locations within each future frame, whereas precipitation evolution varies spatially. To model these local differences, the token-wise router takes $\mathbf{U}$ as input and generates expert probabilities at each spatiotemporal position $(t,y,x)$ using a $1\times1\times1$ convolution and Softmax, as shown in Fig.~\ref{fig:token_moe}:
\begin{equation}
\mathbf{p}_{t,y,x}=
\mathrm{Softmax}\left(
\mathrm{Conv}_{1\times1\times1}(\mathbf{U})_{t,y,x}
\right).
\label{eq:token_router}
\end{equation}
The Top-2 probabilities are renormalized to obtain the routing weights $a_{t,y,x,e}$ for each position.

Each LSB expert processes the entire feature sequence $\mathbf{U}$ using two 3D convolutional layers with GN and SiLU activation. The expert outputs are combined according to the token-wise routing weights, followed by a residual connection and GN:
\begin{equation}
\mathbf{Z}'=
\mathrm{GN}\left(
\mathbf{U}+
\sum_{e=1}^{E}a_e\mathrm{LSB}_e(\mathbf{U})
\right),
\label{eq:token_output}
\end{equation}
where $a_e$ denotes the spatiotemporal routing weight map for expert $e$, shared across feature channels.

\subsection{Training Objective}

\noindent\textbf{Prediction Loss.}
We apply deep supervision to the prediction $\widehat{\mathbf{Y}}^{(l)}$ from each decoder layer using a shared prediction head~\cite{ning2023mimo}:
\begin{equation}
\mathcal{L}_{\mathrm{pred}} =
\frac{1}{L_d}\sum_{l=1}^{L_d}
\left(
\alpha\mathcal{L}_{\mathrm{MSE}}^{(l)}
+\mathcal{L}_{\mathrm{MAE}}^{(l)}
\right),
\label{eq:prediction_loss}
\end{equation}
where MSE and MAE are computed against the ground truth $\mathbf{Y}$, and $\alpha$ weights the MSE term.

\noindent\textbf{Routing Regularization.}
We apply load-balancing~\cite{fedus2022switch} and specialization regularization~\cite{mustafa2022multimodal} to both routers in each decoder layer. Let $\mathbf{p}_i$ denote the expert probabilities of routing unit $i$ before Top-2 selection, and $\mathbf{P}=\frac{1}{N}\sum_{i=1}^{N}\mathbf{p}_i$ their mean over $N$ routing units. The regularization terms are
\begin{equation}
\begin{aligned}
\mathcal{L}_{\mathrm{bal}}
&=E\sum_{e=1}^{E}f_eP_e,\\
\mathcal{L}_{\mathrm{spec}}
&=\frac{1}{N}\sum_{i=1}^{N}
\mathcal{H}(\mathbf{p}_i)
-\mathcal{H}(\mathbf{P}),
\end{aligned}
\label{eq:routing_regularization}
\end{equation}
where $f_e$ is the normalized Top-2 selection frequency of expert $e$, $P_e$ is its mean routing probability, and $\mathcal{H}$ denotes entropy. The two terms encourage balanced expert utilization and diverse, confident routing decisions, respectively.

\noindent\textbf{Overall Objective.}
The overall training objective is:
\begin{equation}
\begin{aligned}
\mathcal{L}
&=\mathcal{L}_{\mathrm{pred}}
+\mathcal{L}_{\mathrm{route}},\\
\mathcal{L}_{\mathrm{route}}
&=\sum_{q\in\{F,T\}}
\left(
\lambda_{\mathrm{bal}}
\overline{\mathcal{L}}_{\mathrm{bal}}^q
+\lambda_{\mathrm{spec}}
\overline{\mathcal{L}}_{\mathrm{spec}}^q
\right),
\end{aligned}
\label{eq:total_loss}
\end{equation}
where $F$ and $T$ denote frame-wise and token-wise routing. The overline indicates averaging across decoder layers, and $\lambda_{\mathrm{bal}}$ and $\lambda_{\mathrm{spec}}$ are the regularization coefficients.

\section{Experiments}

\begin{figure*}[t]
    \centering
    \begin{subfigure}[t]{0.49\textwidth}
        \centering
        \includegraphics[width=\linewidth]{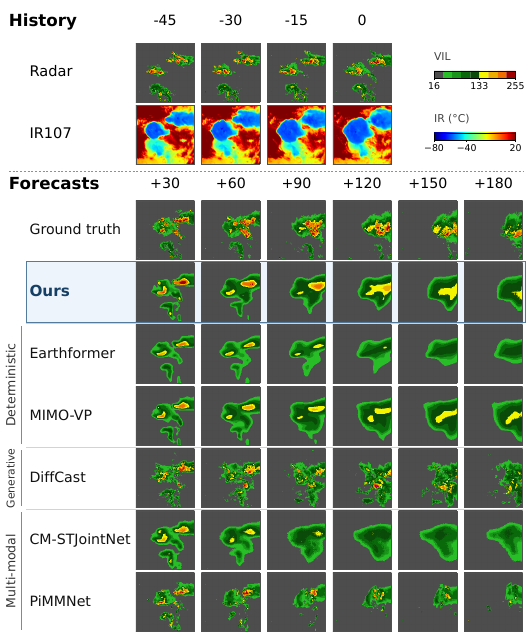}
        \caption{Case 1.}
        \label{fig:visual_case1}
    \end{subfigure}
    \hfill
    \begin{subfigure}[t]{0.49\textwidth}
        \centering
        \includegraphics[width=\linewidth]{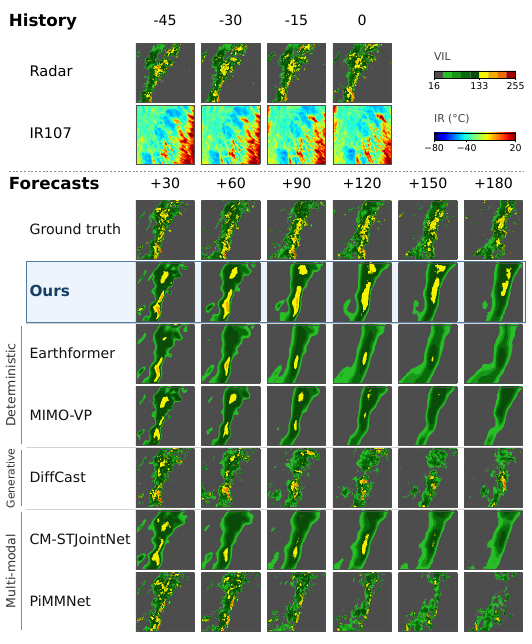}
        \caption{Case 2.}
        \label{fig:visual_case2}
    \end{subfigure}
    \caption{Qualitative comparisons on two SEVIR cases.}
    \label{fig:visual_results}
\end{figure*}

\subsection{Experimental Setup}
\noindent\textbf{Datasets.}
We evaluate SGDG-MRE on SEVIR~\cite{veillette2020sevir} and MMGD~\cite{yu2025pimmnet}, following PiMMNet's preprocessing and forecasting protocols.
At $128\times128$ resolution, we use 12 historical frames to predict 36 future frames on SEVIR and 10 to predict 30 on MMGD, corresponding to one hour of observations and three hours of forecasting.

\noindent\textbf{Metrics.}
We report threshold-averaged Critical Success Index and Heidke Skill Score ($\mathrm{CSI}\text{-}m$ and $\mathrm{HSS}\text{-}m$), together with spatially pooled CSI at $4\times4$ and $16\times16$ scales ($\mathrm{CSI}^{4}\text{-}m$ and $\mathrm{CSI}^{16}\text{-}m$)~\cite{gao2023prediff,yu2024diffcast}.
We also report CSI at two representative thresholds ($\mathrm{CSI}\text{-th}^{1st}$ and $\mathrm{CSI}\text{-th}^{2nd}$): 133/219 for SEVIR and 30/40\,dBZ for MMGD.

\noindent\textbf{Baselines.}
We compare SGDG-MRE with eleven baselines from three categories:
(1) deterministic methods, including SimVP~\cite{gao2022simvp}, Earthformer~\cite{gao2022earthformer}, PastNet~\cite{wu2024pastnet}, EarthFarseer~\cite{wu2024earthfarsser}, and MIMO-VP~\cite{ning2023mimo};
(2) generative methods, including NowcastNet~\cite{zhang2023skilful}, CasCast~\cite{gong2024cascast}, and DiffCast~\cite{yu2024diffcast};
and (3) multimodal methods, including RAIN-F+~\cite{choi2021rain}, CM-STJointNet~\cite{zheng2024cross}, and PiMMNet~\cite{yu2025pimmnet}.
MIMO-VP~\cite{ning2023mimo} is retrained on both datasets using its original configuration; results for the remaining baselines are taken from PiMMNet~\cite{yu2025pimmnet}.

\noindent\textbf{Implementation Details.}
We train SGDG-MRE for 100 epochs using Adam with an effective batch size of 32.
The learning rates are $3\times10^{-4}$ for the backbone and $4.5\times10^{-4}$ for the routers.
All experiments use four NVIDIA RTX A6000 GPUs.
Additional dataset, metric, baseline, and implementation details are provided in the appendix.

\begin{table}[t]
    \centering
    \caption{Ablation study of SGDG-MRE on SEVIR.}
    \label{tab:ablation}

    \small
    \setlength{\tabcolsep}{10pt}
    \renewcommand{\arraystretch}{0.85}

    \newcommand{\AblBlank}{\phantom{0.0000}}

    \resizebox{0.95\columnwidth}{!}{%
    \begin{tabular}{@{}lcccc@{}}
        \toprule
        Variant
        & $\mathrm{HSS}\text{-}m\uparrow$
        & $\mathrm{CSI}\text{-}m\uparrow$
        & $\mathrm{CSI}\text{-}\mathrm{th}^{\mathrm{1st}}\uparrow$
        & $\mathrm{CSI}\text{-}\mathrm{th}^{\mathrm{2nd}}\uparrow$ \\
        \midrule

        w/o Attn MoE
        & 0.3130 & 0.2446 & 0.1824 & 0.0266 \\

        w/o LSB MoE
        & 0.3084 & 0.2425 & 0.1775 & 0.0235 \\

        w/o Sat. Attn
        & 0.3212 & 0.2493 & 0.1905 & 0.0343 \\

        Radar-first
        & 0.3176 & 0.2478 & 0.1860 & 0.0280 \\

        Pre-Sat. Routing
        & 0.3170 & 0.2477 & 0.1808 & 0.0303 \\

        \midrule

        \textbf{Ours}
        & \textbf{0.3340} & \textbf{0.2581} & \textbf{0.2057} & \textbf{0.0413} \\
        \bottomrule
    \end{tabular}%
    }
\end{table}

\subsection{Experimental Results}
\noindent \textbf{Quantitative Evaluation.}
In Table~\ref{tab:main_results}, we compare SGDG-MRE with representative baselines on SEVIR and MMGD.
From results, we can observe that (1) our method achieves the best performance on all six metrics on SEVIR and five of six metrics on MMGD; (2) compared with PiMMNet, SGDG-MRE improves $\mathrm{CSI}\text{-}m$ by 8.45\% and 5.16\% on SEVIR and MMGD, respectively, with consistent gains in $\mathrm{HSS}\text{-}m$. It also outperforms the strongest competing baselines in $\mathrm{CSI}^{4}\text{-}m$ by 16.38\% and 12.00\%, respectively; (3) At the highest evaluated thresholds, SGDG-MRE improves $\mathrm{CSI}\text{-}\mathrm{th}^{\mathrm{2nd}}$ over PiMMNet by 10.43\% on SEVIR and 10.40\% on MMGD, indicating improved skill in forecasting strong radar echoes.
The only exception is $\mathrm{CSI}^{16}\text{-}m$ on MMGD, where our method ranks second to CasCast.
These results demonstrate the effectiveness of SGDG-MRE, which uses satellite predictive priors to guide radar expert routing, especially in improving strong-echo prediction.

\noindent \textbf{Qualitative Evaluation.}
Figure~\ref{fig:visual_results} shows two SEVIR cases with historical radar and IR107 observations. 
In Fig.~\ref{fig:visual_case1}, the blue cloud regions with low brightness temperatures expand and become increasingly connected during the historical period, while orange strong radar echoes remain localized. The subsequent ground truth shows radar echoes becoming more connected and strong echo regions intensifying. SGDG-MRE captures this evolution and retains high-intensity regions at 120--180 minutes, whereas Earthformer and CM-STJointNet largely weaken them into green echoes.
In Fig.~\ref{fig:visual_case2}, the ground truth maintains strong echoes along an elongated band at 120--180 minutes. SGDG-MRE preserves the main high-intensity segments at 120--180 minutes, whereas the deterministic models Earthformer, MIMO-VP, and CM-STJointNet exhibit substantial attenuation of strong echoes at longer lead times. The diffusion-based models DiffCast and PiMMNet generate finer spatial textures, but the shapes and locations of their predicted echoes deviate from the ground truth at longer lead times.

\begin{figure}[t]
    \centering

    \begin{subfigure}[b]{0.49\columnwidth}
        \centering
        \includegraphics[width=\linewidth]{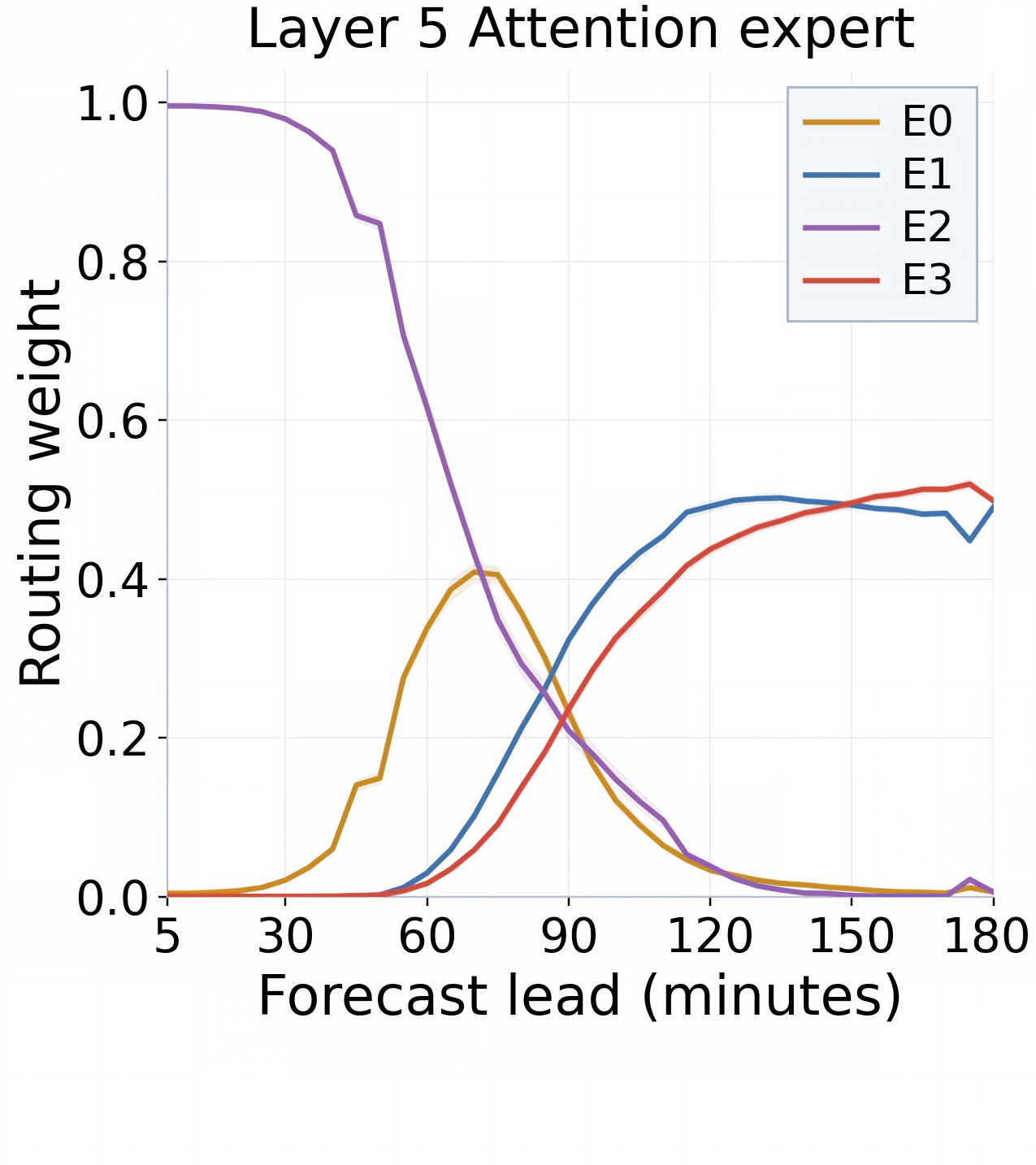}
        \caption{Frame-wise routing}
        \label{fig:expert_routing_attention}
    \end{subfigure}%
    \hfill
    \begin{subfigure}[b]{0.49\columnwidth}
        \centering
        \includegraphics[width=\linewidth]{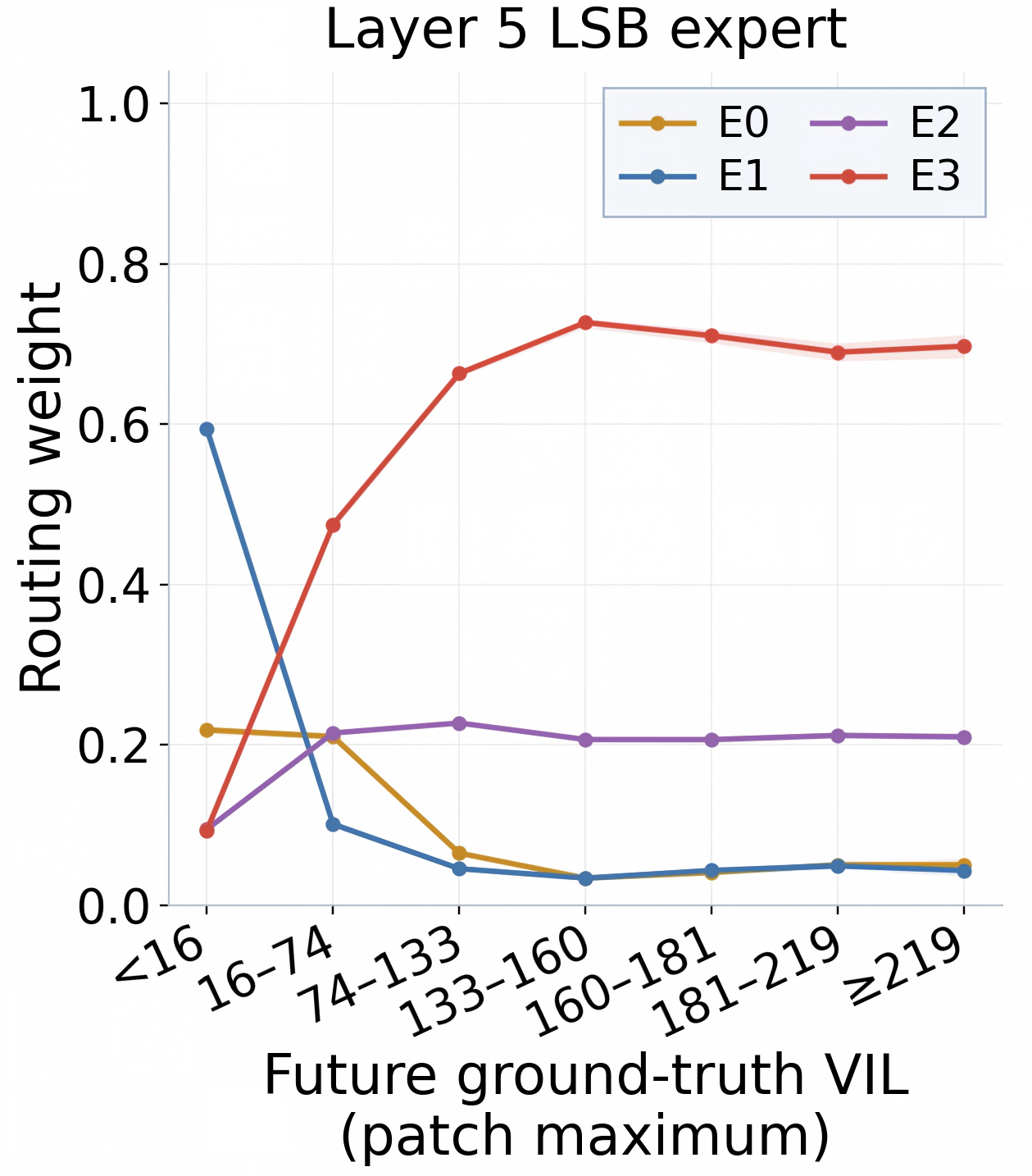}
        \caption{Token-wise routing}
        \label{fig:expert_routing_lsb}
    \end{subfigure}

    \caption{Expert routing weights of SGDG-MRE on SEVIR.}
    \label{fig:expert_routing1}
\end{figure}

\begin{figure}[t]
    \centering

    \begin{subfigure}[b]{0.49\columnwidth}
        \centering
        \includegraphics[width=\linewidth]{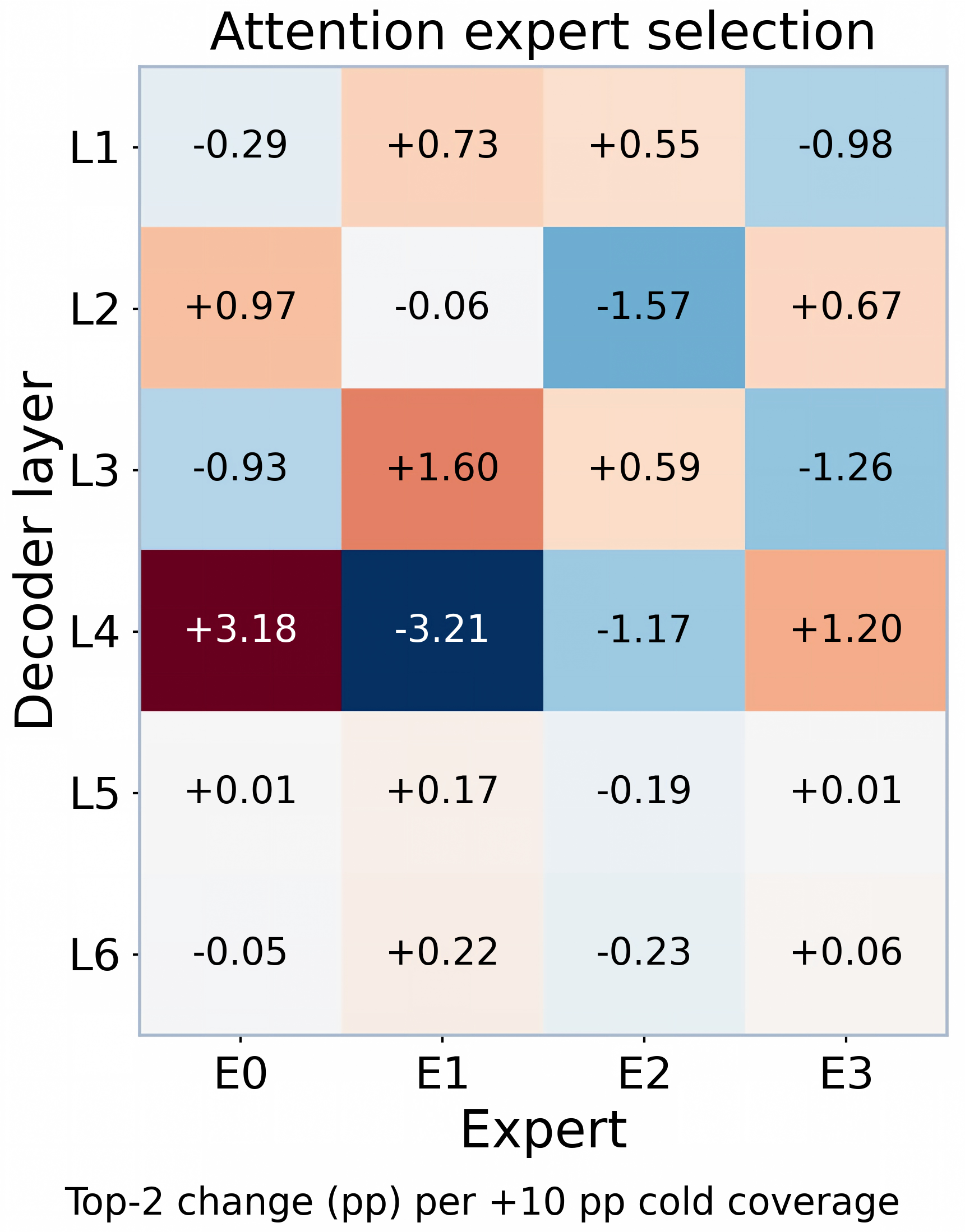}
        \caption{Frame-wise Attention MoE.}
        \label{fig:attention_cold_cloud}
    \end{subfigure}%
    \hfill
    \begin{subfigure}[b]{0.49\columnwidth}
        \centering
        \includegraphics[width=\linewidth]{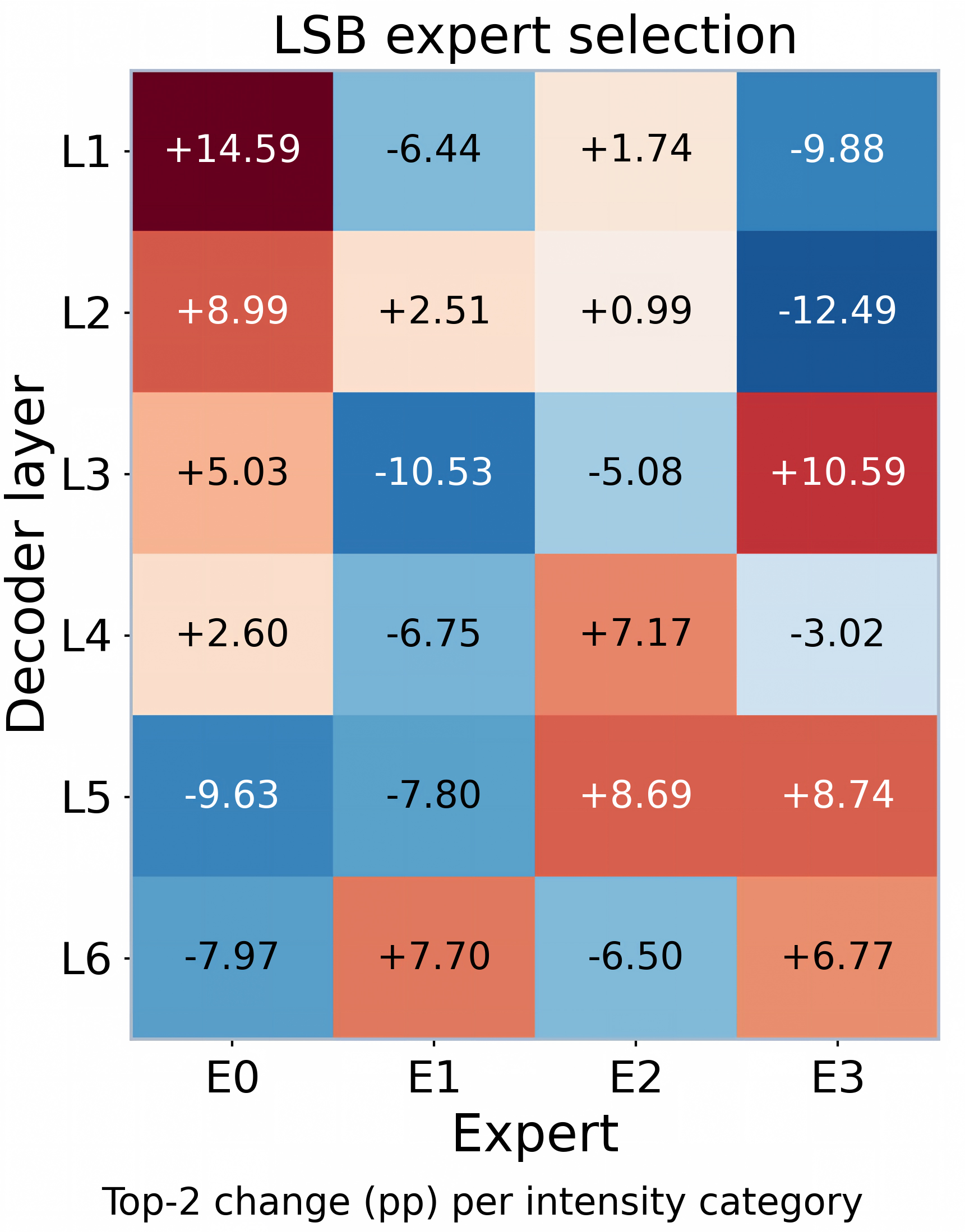}
        \caption{Token-wise LSB MoE.}
        \label{fig:lsb_radar_intensity}
    \end{subfigure}

    \caption{Expert selection preferences across decoder layers on SEVIR.}
    \label{fig:expert_routing2}
\end{figure}

\subsection{Ablation and Routing Analysis}

\noindent\textbf{Is our dual-granularity experts effective?}
The \textit{w/o Attn MoE} and \textit{w/o LSB MoE} variants respectively replace the corresponding expert modules with shared radar attention and a shared LSB. Both modifications degrade all four metrics.
The relative decrease in $\mathrm{CSI}\text{-}\mathrm{th}^{\mathrm{2nd}}$ reaches 35.59\% without the frame-wise experts and 43.10\% without the token-wise experts, compared with decreases of 5.23\% and 6.04\% in $\mathrm{CSI}\text{-}m$.
These larger relative losses at the highest threshold highlight the contributions of both expert modules to strong-echo prediction.

\noindent\textbf{Is our satellite guidance prior effective?}
\textit{w/o Sat. Attn} removes satellite cross-attention; \textit{Radar-first} reverses the order of radar and satellite cross-attention; and \textit{Pre-Sat. Routing} uses features before satellite cross-attention for frame-wise routing while retaining satellite-conditioned features for radar attention.
All three variants underperform the full model across all four metrics.
Their relative decreases in $\mathrm{CSI}\text{-}m$ range from 3.41\% to 4.03\%, while $\mathrm{CSI}\text{-}\mathrm{th}^{\mathrm{2nd}}$ drops by 16.95\%, 32.20\%, and 26.63\%, respectively. These larger losses at the highest threshold highlight the importance of satellite conditioning for strong-echo prediction, while the \textit{Pre-Sat. Routing} results further support using satellite-refined features for frame-wise expert selection.

\noindent\textbf{How does our expert routing work?}
Figures~\ref{fig:expert_routing1} and~\ref{fig:expert_routing2} show expert routing patterns on SEVIR.
For the frame-wise Attention MoE, layer 5 exhibits temporal preferences: E2 dominates early forecasts, E0 peaks at intermediate times, and E1 and E3 receive most of the routing weight at longer leads.
Across decoder layers, Top-2 selection also varies with cold-cloud coverage within historical weak echo regions, with positive trends for layer 3 E1 and layer 4 E0.
These observations suggest routing preferences associated with both forecast lead time and satellite cloud conditions.
For the token-wise LSB MoE, routing weights grouped post hoc by the maximum VIL in future ground-truth patches show intensity preferences, and Top-2 selection also varies across historical radar intensity categories.

\begin{figure}[t]
    \centering

    \begin{subfigure}[b]{0.49\columnwidth}
        \centering
        \includegraphics[width=\linewidth]{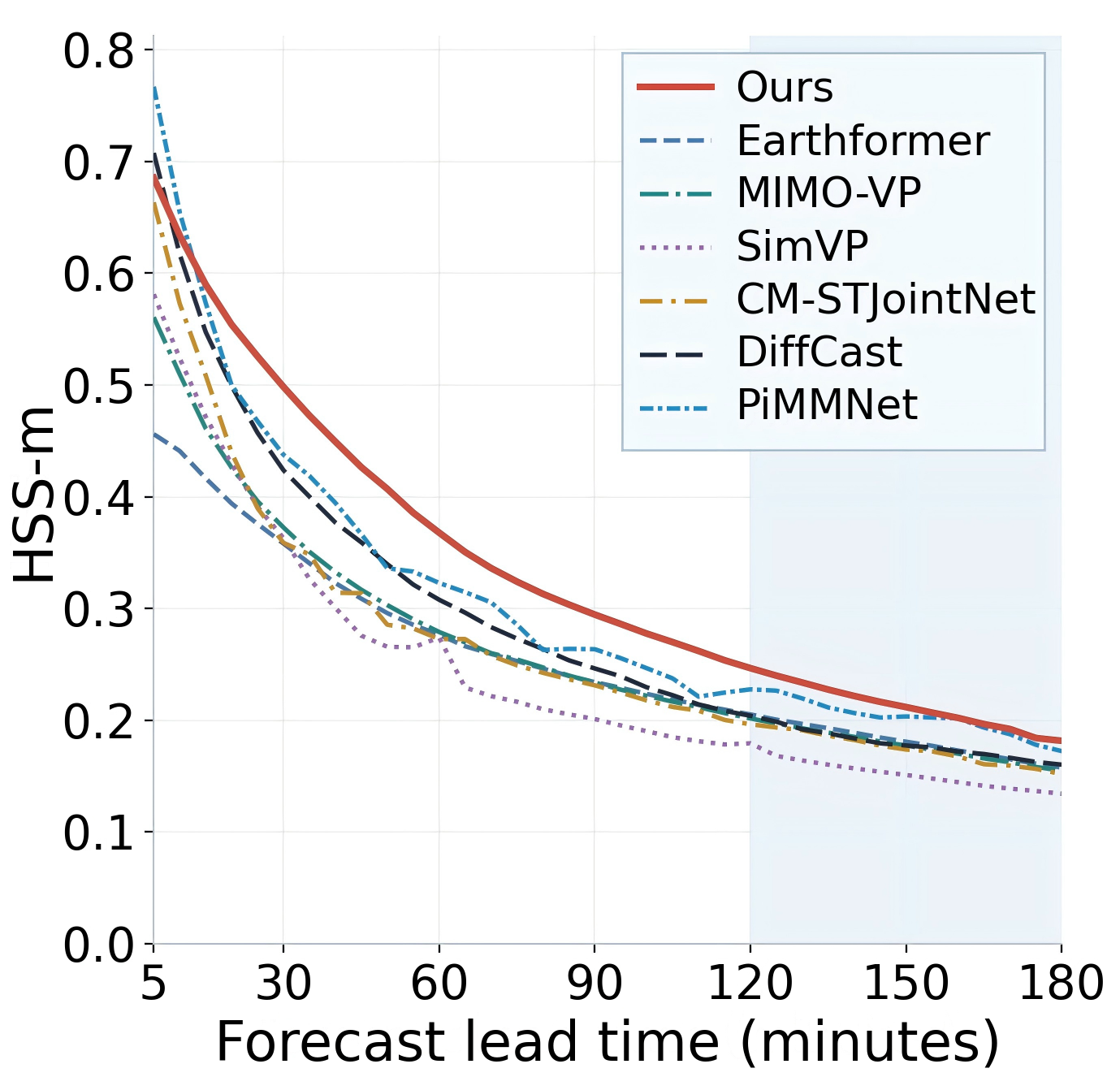}
        \caption{HSS-m}
        \label{fig:lead_time_hss}
    \end{subfigure}%
    \hfill
    \begin{subfigure}[b]{0.49\columnwidth}
        \centering
        \includegraphics[width=\linewidth]{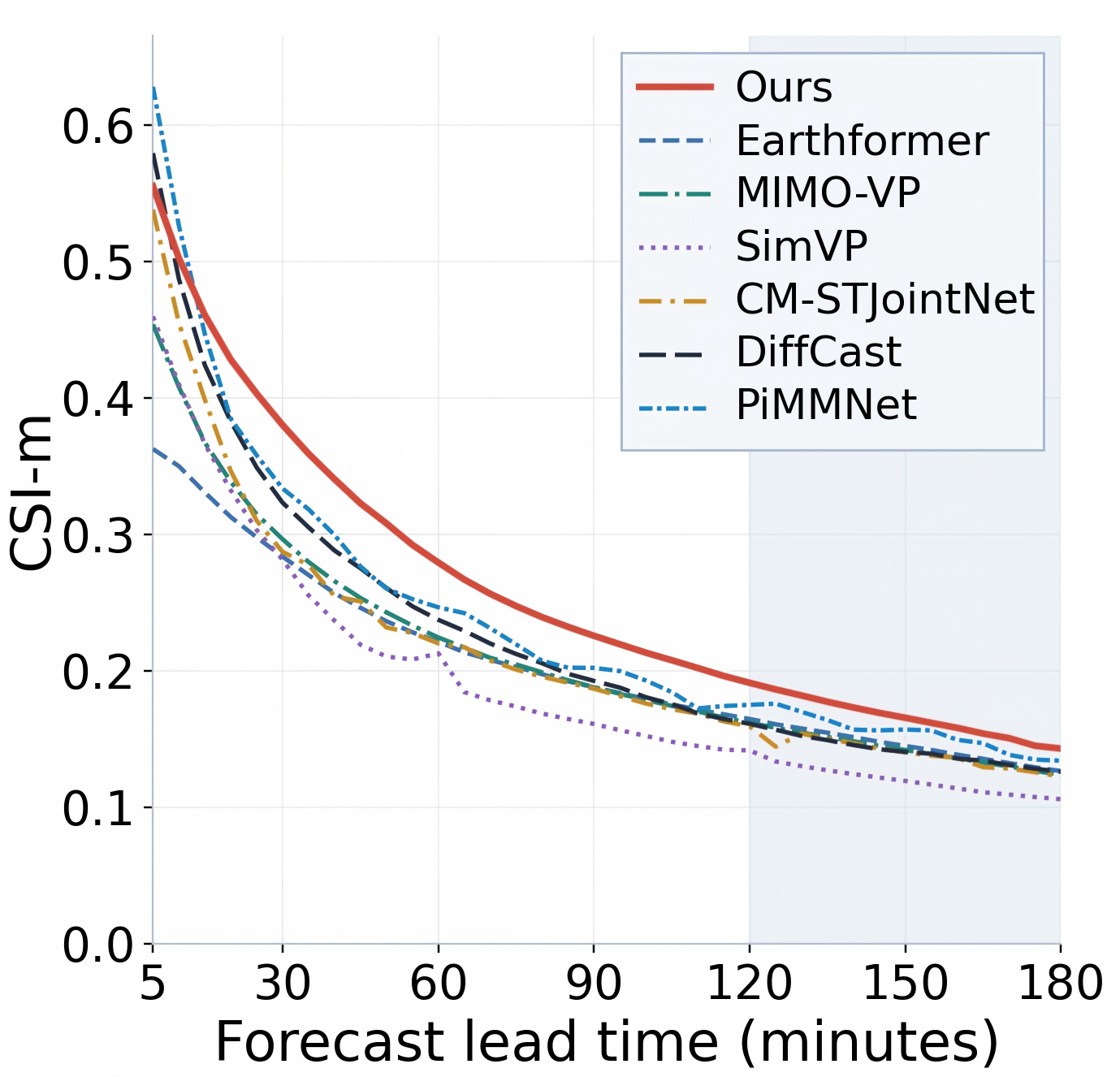}
        \caption{CSI-m}
        \label{fig:lead_time_csi}
    \end{subfigure}

    \caption{HSS-m and CSI-m metrics at different prediction time steps for various methods on SEVIR.}
    \label{fig:lead_time}
\end{figure}

\noindent\textbf{How does SGDG-MRE perform at longer lead times?}
Figure~\ref{fig:lead_time} compares $\mathrm{CSI}\text{-}m$ and $\mathrm{HSS}\text{-}m$ across forecast times on SEVIR.
SGDG-MRE outperforms representative baselines on both metrics over most of the forecast period.
Notably, it maintains the highest $\mathrm{CSI}\text{-}m$ throughout 120--180 minutes, while retaining leading performance in $\mathrm{HSS}\text{-}m$.
These results demonstrate its effectiveness in long-range precipitation nowcasting.
\section{Conclusion}
In this paper, we proposed SGDG-MRE for multimodal precipitation nowcasting.
The framework exploits the asymmetric predictive roles of radar and satellite observations by using satellite-derived cloud development as a predictive prior to guide radar expert selection.
Frame-wise attention experts and token-wise local spatiotemporal experts adapt radar modeling to different future frames and spatial positions.
Experiments on SEVIR and MMGD demonstrate improved performance, particularly for strong echoes and at longer horizons.
\section*{LLM Usage Statement}
We used OpenAI's ChatGPT as an auxiliary tool for the language polishing of the manuscript, the retrieval of relevant literature, the implementation of part of the code, the analysis of experimental results and the visual optimization of the chart.
The core research ideas, datasets, and scientific conclusions were not generated by LLMs. 
All AI-assisted content was reviewed and verified by the authors, who take full responsibility for the submitted work.
{
    \small
    \bibliographystyle{ieeenat_fullname}
    \bibliography{main}
}

\clearpage
\maketitlesupplementary

\section{Dataset and Evaluation Details}
\label{app:dataset_eval}

\subsection{Dataset Details}
\noindent\textbf{SEVIR.}
SEVIR~\cite{veillette2020sevir} is a multimodal meteorological dataset collected over the continental United States from 2017 to 2020. Following PiMMNet~\cite{yu2025pimmnet}, we use vertically integrated liquid (VIL) observations from NEXRAD radar and two infrared channels (IR069 and IR107) from the GOES-16 satellite. The radar and satellite observations are temporally aligned at 5-minute intervals. Each event originally contains 49 frames. We retain the first 48 frames, using the first 12 frames as historical observations and the subsequent 36 radar frames as prediction targets. All frames are downsampled to $128\times128$, and each event contributes one sample without additional sliding-window sampling. 
We split the dataset chronologically into training, validation, and test sets, with boundaries at January 1, 2019, and June 1, 2019.

\noindent\textbf{MMGD.}
MMGD~\cite{yu2025pimmnet} is a multimodal precipitation dataset collected in Guangdong, China, from 2018 to 2022. It combines Doppler radar reflectivity with three infrared channels (IR625, IR071, and IR107) from the FengYun-4A satellite. We directly use the data preprocessed by PiMMNet~\cite{yu2025pimmnet}, in which radar and satellite observations have been spatially and temporally aligned. Each sample contains 40 frames at 6-minute intervals with a spatial resolution of $128\times128$. We use the first 10 frames as historical observations to predict the subsequent 30 radar frames. 
We split the dataset chronologically into training, validation, and test sets, with boundaries at January 1, 2021, and August 1, 2021.

\subsection{Evaluation Metrics}
Following PiMMNet~\cite{yu2025pimmnet}, we evaluate forecasting performance using the Critical Success Index (CSI) and Heidke Skill Score (HSS).

\noindent\textbf{CSI and HSS.}
For each forecast lead time $t$ and threshold $\tau_k$, we binarize the predicted and ground-truth radar fields and aggregate true positives ($a$), false positives ($b$), false negatives ($c$), and true negatives ($d$) across all test samples and spatial locations. CSI and HSS are computed as
\begin{equation}
\begin{aligned}
\mathrm{CSI}_{t,k}
&= \frac{a}{a+b+c},\\
\mathrm{HSS}_{t,k}
&= \frac{2(ad-bc)}
{(a+c)(c+d)+(a+b)(b+d)}.
\end{aligned}
\end{equation}
The overall CSI-m and HSS-m are obtained by averaging equally over $T$ forecast lead times and $K$ evaluation thresholds, with undefined scores set to zero:
\begin{equation}
\begin{aligned}
\mathrm{CSI}\text{-}m
&= \frac{1}{KT}
\sum_{k=1}^{K}\sum_{t=1}^{T}
\mathrm{CSI}_{t,k},\\
\mathrm{HSS}\text{-}m
&= \frac{1}{KT}
\sum_{k=1}^{K}\sum_{t=1}^{T}
\mathrm{HSS}_{t,k}.
\end{aligned}
\end{equation}

For SEVIR, we use evaluation thresholds of $[16,74,133,160,181,219]$ (VIL codes), while MMGD uses $[20,30,35,40]$ dBZ. We additionally report $\mathrm{CSI}\text{-th}^{\mathrm{1st}}$ and $\mathrm{CSI}\text{-th}^{\mathrm{2nd}}$ at 133/219 for SEVIR and 30/40 dBZ for MMGD, respectively.

\noindent\textbf{Spatially Pooled CSI.}
Following PreDiff~\cite{gao2023prediff} and DiffCast~\cite{yu2024diffcast}, we evaluate CSI at $4\times4$ and $16\times16$ spatial pooling scales. For each scale $s\in\{4,16\}$, we apply non-overlapping $s\times s$ max pooling with stride $s$ to the predicted and ground-truth radar fields before thresholding. Using the same contingency-count notation, the superscript $(s)$ denotes the corresponding counts after pooling. Unlike CSI-m, pooled CSI aggregates the counts across forecast lead times before computing the score:
\begin{equation}
\mathrm{CSI}^{s}\text{-}m =
\frac{1}{K}\sum_{k=1}^{K}
\frac{
\sum_{t=1}^{T}a^{(s)}_{t,k}
}{
\sum_{t=1}^{T}
\left(
a^{(s)}_{t,k}
+b^{(s)}_{t,k}
+c^{(s)}_{t,k}
\right)
}.
\end{equation}
The resulting metrics are denoted as $\mathrm{CSI}^{4}\text{-}m$ and $\mathrm{CSI}^{16}\text{-}m$, respectively.

\section{Implementation Details}
\label{app:implementation}

\noindent\textbf{Model Configuration.}
The encoder and decoder each contain 6 layers, with a hidden dimension of 128 and 8 attention heads. 
Patch embedding first rearranges each non-overlapping $2\times2$ spatial patch along the channel dimension. We then apply a $3\times3$ convolution with stride 2, followed by group normalization and SiLU activation. The resulting feature maps have size $128\times32\times32$ per frame.
Each decoder layer contains 4 attention experts and 4 LSB experts, both using Top-2 routing. The rank of the expert-specific query updates is set to $r=16$. Each LSB consists of two $3\times3\times3$ convolutions with channel dimensions $128\rightarrow256\rightarrow128$, each followed by group normalization and SiLU activation.

\noindent\textbf{Training Details.}
We train SGDG-MRE for 100 epochs using Adam with an effective batch size of 32 and no weight decay. The initial learning rates are $3\times10^{-4}$ for the backbone and $4.5\times10^{-4}$ for the routers. We use ReduceLROnPlateau with a factor of 0.5 and a patience of 3, monitored by validation MSE. We set the MSE loss weight to $\alpha=10$. 
We increase $\lambda_{\mathrm{spec}}$ linearly from 0 to $5\times10^{-4}$ over epochs 5–15, and $\lambda_{\mathrm{bal}}$ from 0 to $10^{-3}$ over epochs 10–20. The coefficients are updated at each optimization step. Each coefficient remains fixed after reaching its final value and is used for both routers.
We select the checkpoint with the highest validation CSI-m, breaking ties by lower validation MSE. All experiments are conducted on 4 NVIDIA RTX A6000 GPUs (48 GB each).

\noindent\textbf{Baseline Settings.}
We follow the data preprocessing, dataset splits, and forecasting protocols of PiMMNet~\cite{yu2025pimmnet}. We retrain MIMO-VP~\cite{ning2023mimo} on both datasets using its original model configuration. Results for the remaining baselines are taken from PiMMNet~\cite{yu2025pimmnet}.

\section{Details of Expert Routing Analysis}
\label{app:routing_analysis}

\noindent\textbf{Frame-wise Attention Routing.}
For Fig.~\ref{fig:expert_routing_attention}, we average the renormalized Top-2 routing weights from the fifth decoder layer across events at each forecast lead time. Unselected experts have zero weight.
For Fig.~\ref{fig:attention_cold_cloud}, we examine the relationship between historical cold-cloud coverage and expert selection. Each historical radar frame is divided into non-overlapping regions of $32\times32$ pixels. For each region, we average the fraction of pixels with VIL $\geq133$ over the last three historical frames. Regions with an average fraction of at most 1\% are defined as weak echo regions. For each event, cold-cloud coverage is computed as the fraction of pixels with IR107 brightness temperatures $\leq-50^\circ$C across these regions and the same three frames. Events without weak echo regions are excluded. We use linear regression to estimate the association between cold cloud coverage and expert Top-2 selection, adjusting for four radar covariates.
Two summarize the full image over the last three historical frames: mean VIL and the fraction of pixels with VIL $\geq 133$.
The other two are mean VIL within weak echo regions and the fraction of image area occupied by these regions. We standardize these covariates and include their linear terms, squares, and all pairwise interactions in the regression.
We average the coefficients over forecast lead times.
Each reported value represents the change in selection rate, in percentage points, for an increase of 10 percentage points in cold cloud coverage.

\newpage
\noindent\textbf{Token-wise LSB Routing.}
For Fig.~\ref{fig:expert_routing_lsb}, we analyze the fifth decoder layer by grouping its renormalized Top-2 routing weights post hoc according to future ground-truth VIL. Each future VIL frame is mapped to the $32\times32$ routing grid using max pooling, and the resulting patch maxima are divided into seven intervals using thresholds of $16,74,133,160,181,$ and $219$. Routing weights are averaged over all corresponding tokens across events and forecast lead times. 
For Fig.~\ref{fig:lsb_radar_intensity}, we instead use the patch maximum VIL from the last historical radar frame, with the same seven intensity intervals. We fit weighted linear regressions with a separate intercept for each event to relate expert Top-2 selection rates to intensity category.
For each event, we assign equal weights to its nonempty intensity categories, with the weights summing to one.
We average the slopes over forecast lead times.
Each reported slope represents the change in selection rate, in percentage points, for an increase of one intensity category.

\begin{figure*}[p]
    \centering
    \includegraphics[width=\textwidth]{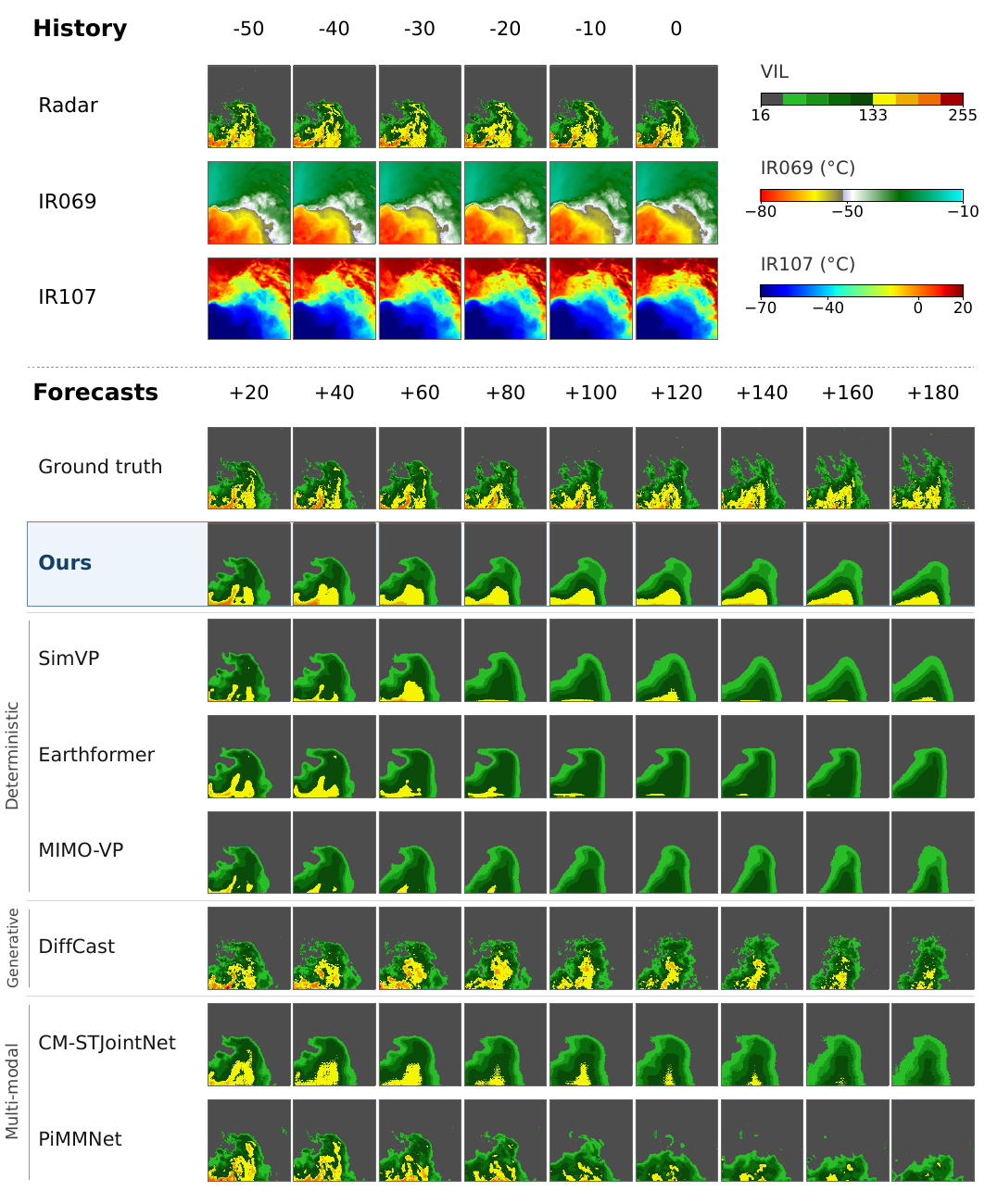}
    \caption{Additional qualitative comparison on SEVIR (Case 1).}
    \label{fig:more_sevir1}
\end{figure*}

\begin{figure*}[p]
    \centering
    \includegraphics[width=\textwidth]{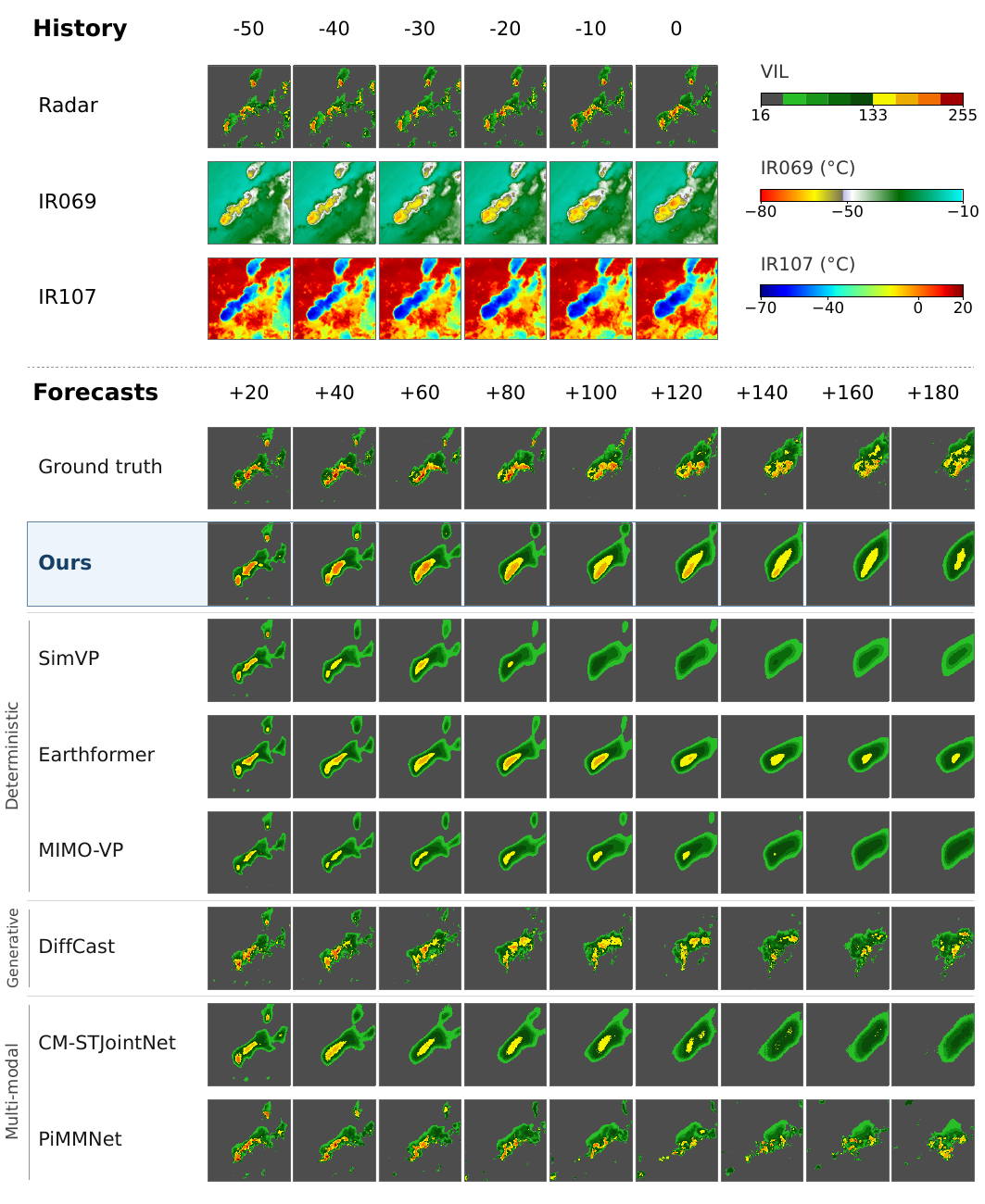}
    \caption{Additional qualitative comparison on SEVIR (Case 2).}
    \label{fig:more_sevir2}
\end{figure*}

\section{More Qualitative Results}
\label{app:qualitative}
Figures~\ref{fig:more_sevir1} and~\ref{fig:more_sevir2} present two additional qualitative comparisons on SEVIR. The historical infrared observations provide complementary information about cloud structures, which SGDG-MRE uses to guide subsequent radar modeling. In both cases, SGDG-MRE preserves the main echo regions and maintains strong echoes at longer lead times, whereas several deterministic baselines exhibit substantial attenuation.

\end{document}